\documentclass[letterpaper]{article} 
\PassOptionsToPackage{table}{xcolor}
\usepackage{aaai2027}
\usepackage[hyphens]{url}  
\usepackage{graphicx} 
\usepackage{natbib}  
\usepackage{caption} 
\usepackage[utf8]{inputenc}
\usepackage{xcolor}
\usepackage{booktabs}
\usepackage{multirow}
\usepackage{array}
\usepackage{arydshln}
\usepackage{amsmath}
\usepackage{amssymb}
\usepackage[nopatch=footnote]{microtype}

\definecolor{light_purple}{RGB}{235,236,242}
\definecolor{light_blue}{RGB}{244,249,254}
\definecolor{bgcolor}{RGB}{242, 243, 245}
\definecolor{deepRose}{HTML}{000000}
\newcommand{\rev}[1]{\textcolor{deepRose}{#1}}

\newcommand{\bskill}{\textsc{B-Skill}}

\renewcommand{\arraystretch}{1.1}

\title{B-Skill: Training an LLM to Generate Agent Skills Through Bayesian Updating}
\author{
    \rev{Xinyi Wang\textsuperscript{\rm 1},
    Jinyi Han\textsuperscript{\rm 2},
    Zishang Jiang\textsuperscript{\rm 1},
    Tingyun Li\textsuperscript{\rm 1},
    Jiaqing Liang\textsuperscript{\rm 1}}\corresponding
}
\affiliations{
    \rev{\textsuperscript{\rm 1}School of Data Science, Fudan University}\\
    \rev{\textsuperscript{\rm 2}Shanghai Institute of Artificial Intelligence for Education, East China Normal University}\\
    \rev{xinywang24@m.fudan.edu.cn}
}

\begin{document}

\maketitle

\begin{abstract}
Skills allow large language model (LLM) agents to reuse experience across related tasks.
However, the same skill may help one model but harm another, so skill utility depends on the model that follows it.
Generating or revising a skill should therefore use that model's behavior.
We formulate this process as generalized Bayesian updating.
Supervised fine tuning (SFT) defines a prior over plausible candidates, while paired executions provide behavioral evidence about their effects on the recorded source task.
Based on this formulation, we propose Bayesian-Skill (\bskill{}), a method that trains an LLM to generate or revise a skill from a task, a trajectory, and an optional existing skill.
SFT first teaches the LLM to generate plausible candidates, and reinforcement learning (RL) then uses the resulting posterior preference to train it to produce skills that improve agent behavior.
Across models and benchmarks, skills produced by the trained LLM consistently improve evaluation models over strong baselines and adapt to different model behaviors.
\rev{Our code is available on GitHub\footnote{\url{https://github.com/ViviqwerAsd/B-Skill}}.}
\end{abstract}

\rev{\section{Introduction}}

\rev{Recent progress has made large language model (LLM) agents increasingly capable, yet even strong agents may still struggle to execute tasks reliably.
They can reason over observations, use tools, and attempt realistic software, terminal, and interactive tasks~\cite{yao2023react, sumers2024coala, jimenez2024swebench, merrill2026terminalbench}.
Reliable execution often depends on stable procedures, failure checks, and environment rules that are difficult to recover from model weights alone~\cite{shinn2023reflexion, zhao2024expel, wang2023voyager}.
This limitation is especially serious in long-horizon tasks, where a missed rule or unchecked failure can propagate across interactions and undermine the final outcome~\cite{trivedi2024appworld, barres2025tau2bench}.}

\begin{figure}[t]
\centering
\includegraphics[width=\columnwidth]{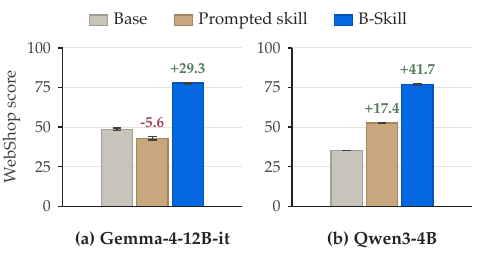}
\caption{The same prompted skill helps Qwen but hurts Gemma, while \bskill{} improves both. Skill utility depends on the model that uses it.}
\label{fig:intro_main_results}
\end{figure}

\rev{Skills can improve agent success on new, related tasks, but useful skills remain difficult to produce at scale~\cite{li2026skillsbench, zhou2026skillgenbench}.
They turn past agent experience and human expertise into reusable procedures, checks, and recovery rules~\cite{wang2023voyager, anthropic2025agentskills}.
Recent methods such as SkillRL and D2Skill automate skill construction by jointly learning an agent policy and its skill bank~\cite{xia2026skillrl, tu2026d2skill}.
This design ties the learned guidance to the policy that produced and used it.
Different agents respond differently to the same guidance, so these methods cannot directly generate suitable skills for a new agent~\cite{yu2026masa, chen2026skvm}.}

\rev{\textbf{An LLM trained to generate and revise skills should condition each skill on the behavior of the agent that will use it.}
A skill that helps one agent may harm another, which makes a single fixed skill unreliable across agents.
Figure~\ref{fig:intro_main_results} illustrates this contrast.
The same fixed skill written by DeepSeek-V4-Flash~\cite{deepseekai2026deepseekv4} helps Qwen~\cite{yang2025qwen3} but hurts Gemma~\cite{gemmateam2026gemma4} on WebShop~\cite{yao2022webshop}.
The agent's own trajectory records its actions, observations, and final outcome, which reveals useful behavior to retain and errors to correct~\cite{shinn2023reflexion, zhao2024expel}.
That record does not reveal how the agent would behave under a newly proposed skill.}

\rev{Motivated by these observations, we propose \textbf{Bayesian-Skill} (\bskill{}), a method that trains an LLM to generate new skills and revise existing ones for different models through generalized Bayesian updating.
Supervised fine tuning (SFT) first learns a proposal distribution over plausible skill candidates~\cite{ouyang2022training}.
During reinforcement learning (RL), the model that produced the input trajectory evaluates each candidate by executing it on the recorded source task, and the resulting outcome is compared with the recorded outcome~\cite{li2026skillsbench, zhou2026skillgenbench}.
Generalized Bayesian updating combines the SFT prior with this paired evidence to define a reward that favors verified repairs, penalizes regressions, and considers token savings only when both executions succeed~\cite{bissiri2016general}.
Group Relative Policy Optimization (GRPO) then uses this reward to further train the LLM~\cite{shao2024deepseekmath, guo2025deepseekr1}.
At inference, the trained LLM directly generates or revises a skill from a trajectory without additional candidate executions.
As Figure~\ref{fig:intro_main_results} shows, \textbf{the LLM trained with \bskill{} produces skills that improve both evaluation models, so one trained LLM can generate distinct guidance for different models.}}

In summary, we make three contributions.
\begin{enumerate}
    \item \textbf{Bayesian updating for skill generation.}
    We formulate skill generation as inference over model-dependent value and combine an SFT prior with paired behavioral evidence from the same feedback model.
    \item \textbf{A unified training method for skill generation and revision.}
    We introduce \bskill{}, which trains an LLM to generate new skills and revise existing ones from each model's trajectory, allowing one trained model to produce guidance suited to different models.
    \item \textbf{Evidence for the proposed mechanism.}
    Through cross-model transfer tests, repeated updating, and reward ablations, we show that conditioning on each model's behavior produces skills suited to that model, that successive revisions accumulate corrections, and that paired behavioral evidence identifies useful updates.
\end{enumerate}

\rev{\section{Problem Formulation}
\label{sec:theory}}

\rev{We formulate skill generation as inference over an unobserved, model-dependent skill value, where generation includes creating an initial skill and revising an existing one.
SFT defines a prior over plausible candidates, while paired executions provide evidence about how each candidate changes the behavior of the model that will use it.
Generalized Bayesian updating combines them into a posterior preference used for RL~\cite{murphy2012machine, ghahramani2015probabilistic, bissiri2016general}.}

\subsection{Skill Generation from Agent Experience}
\rev{Let $c$ denote a task type and $\mathcal{D}_c$ its task distribution.
We distinguish a source task $x\sim\mathcal{D}_c$ from a new task $x'\sim\mathcal{D}_c$, where $x'$ and $x$ do not overlap.
Let $m$ be the agent model whose experience is used to construct the skill and whose behavior the skill is intended to improve.
Executing $m$ on $x$ with its current skill $u_{\mathrm{old}}$ produces a trajectory $\tau^{m,\mathrm{old}}$ that records its actions, observations, and final result.}

\rev{Let $\pi_\theta$ denote the LLM trained to generate and revise skills.
Given the context $\bar z=(x,\tau^{m,\mathrm{old}},u_{\mathrm{old}})$, it samples a candidate skill $u\sim\pi_\theta(\cdot\mid\bar z)$.
For initial generation $u_{\mathrm{old}}$ is empty and the trajectory is collected without skill guidance, and for revision both the current skill and its trajectory are provided.
A feasible output belongs to $\mathcal{S}$, the set accepted by the fixed skill schema.}

\rev{The candidate should extract procedures and checks from $x$ that remain useful on $x'$ rather than describe a solution specific to $x$, and its value on $x'$ is unknown when it is proposed, which makes skill generation an inference problem rather than supervised learning alone.
Repeated updating takes the generated skill as the next $u_{\mathrm{old}}$ and adds a trajectory from another related task, so the current skill carries earlier revisions and each new trajectory adds information.}

\subsection{SFT as a Proposal Prior}
Let $\mathcal{D}_{\mathrm{SFT}}$ contain supervised pairs $(\bar z,u^\star)$.
For generation $u^\star$ is a new skill, and for revision it keeps useful guidance from $u_{\mathrm{old}}$ and adds information from the new trajectory.
The first stage learns a proposal distribution by maximum likelihood
\begin{equation}
\label{eq:sft-objective}
\theta_{\mathrm{SFT}}
=\arg\max_\theta
\mathbb{E}_{(\bar z,u^\star)\sim\mathcal{D}_{\mathrm{SFT}}}
\left[\log\pi_\theta(u^\star\mid\bar z)\right].
\end{equation}

\rev{Equation~\ref{eq:sft-objective} learns a distribution over plausible and reusable skills~\cite{ouyang2022training}.
The compatibility of a sampled candidate $u_i$ with the fixed SFT model gives a score $\eta_i$ in $(0,1)$, which induces a weak prior $p_0(q_i\mid\eta_i)$ over a latent preference variable $q_i$.
That variable supports candidate ranking and is not a calibrated probability of downstream success.
The prior reflects patterns in the supervised targets but holds no evidence about how the agent behaves under $u_i$.}

\subsection{Skill Value Depends on the Model}
When model $m$ follows skill $u$ on a new task $x'$, it induces a trajectory distribution $P_m(\tau\mid x',u)$.
For a binary verifier $y(\tau)\in\{0,1\}$, its value on one task is $V_m(u\mid x')=\mathbb{E}_{\tau\sim P_m(\cdot\mid x',u)}[y(\tau)]$.
We define its value for task type $c$ by averaging over new tasks, $V_m(u\mid c)=\mathbb{E}_{x'\sim\mathcal{D}_c}[V_m(u\mid x')]$.
The model-dependent gain from a candidate is
\begin{equation}
\label{eq:conditional-skill-value}
\Delta V_m(u,u_{\mathrm{old}}\mid c)
=V_m(u\mid c)-V_m(u_{\mathrm{old}}\mid c).
\end{equation}
For initial generation, the second term is the model's value without skill guidance.

The quantity in Eq.~\ref{eq:conditional-skill-value} is latent during training, because estimating it directly would require executing every candidate on many unseen tasks, and the preference variable $q_i$ represents uncertainty about this objective for candidate $u_i$.
During RL, feedback models $m\in\mathcal{M}_{\mathrm{fb}}$ provide behavioral evidence by executing candidates without being updated.
Starting from $\pi_{\theta_{\mathrm{SFT}}}$, the ideal behavioral objective is
\begin{equation}
\label{eq:skill-model-objective}
\theta^\star
=\arg\max_\theta
\mathbb{E}_{m\sim\mathcal{M}_{\mathrm{fb}},c,\bar z}
\mathbb{E}_{\substack{u\sim\pi_\theta(\cdot\mid\bar z)\\u\in\mathcal{S}}}
\left[\Delta V_m(u,u_{\mathrm{old}}\mid c)\right].
\end{equation}

\rev{Since $P_m$ depends on $m$, different models may rank the same skills differently~\cite{yu2026masa, chen2026skvm}, so a posterior preference learned from one model's behavior need not hold for another.
At evaluation the trained LLM can use a trajectory from $m\in\mathcal{M}_{\mathrm{eval}}$, including models that gave no RL feedback, and we test this transfer empirically.}

\subsection{Paired Outcomes as Behavioral Evidence}
\rev{The downstream value in Eq.~\ref{eq:conditional-skill-value} cannot be measured for every candidate during training.
Under a within-type transfer assumption, we instead compare the current and candidate skills on the recorded source task $x$.
For candidate $u_i$, the recorded execution under $u_{\mathrm{old}}$ and a new execution under $u_i$ by the same feedback model on the same task give $e_i^m=(y_{\mathrm{old}}^m,y_i^m,C_{\mathrm{old}}^m,C_i^m)$ with outcome change $\Delta_i^y=y_i^m-y_{\mathrm{old}}^m$, where $y$ is the binary outcome and $C$ is the execution token cost.
A positive or negative $\Delta_i^y$ denotes repair or regression, and when $\Delta_i^y=0$ the outcome pair separates preserved success from persistent failure.}

\rev{A reward that depends only on $y_i^m$ discards the reference outcome and scores the candidate in isolation rather than the change caused by replacing the current guidance, whereas paired evidence keeps both the direction of change and the resulting state.
\textbf{Outcome-only feedback scores a candidate, whereas paired feedback provides evidence about its behavioral effect.}}

We map $e_i^m$ to soft behavioral evidence $w_i\in[0,1]$.
Given the SFT-induced prior, generalized Bayesian updating gives
\begin{equation}
\label{eq:generalized-bayes-skill}
\widetilde p(q_i\mid\eta_i,w_i)
\propto
p_0(q_i\mid\eta_i)
\exp\!\left[-\ell(q_i;w_i)\right],
\end{equation}
where $\ell(q_i;w_i)=-w_i\log q_i-(1-w_i)\log(1-q_i)$~\cite{bissiri2016general}.
The resulting posterior preference combines what the SFT examples suggest with what the same model does under the candidate.
\rev{Our method instantiates this prior and behavioral evidence.}

\rev{The paired execution observes behavior on the source task rather than the downstream value in Eq.~\ref{eq:skill-model-objective}.
We assume that procedures and failure patterns remain relevant within task type $c$ and then test the relation between this training evidence and performance on disjoint new tasks.}

\rev{\section{Method}
\label{sec:methods}}

\rev{Based on the formulation above, we propose \bskill{}, a two-stage method that trains an LLM to generate skills from model trajectories, either from scratch or by revising existing guidance.
SFT teaches the LLM to produce valid skill proposals from $\bar z$.
RL applies generalized Bayesian updating to combine the SFT prior with paired behavioral evidence from the source task and turns the resulting posterior preference into its reward.
During RL each feedback model $m\in\mathcal{M}_{\mathrm{fb}}$ executes candidates associated with its own trajectory while only $\pi_\theta$ is updated, and at evaluation the trained LLM reads a trajectory from $m\in\mathcal{M}_{\mathrm{eval}}$ and produces one skill without candidate evaluation.}

\begin{figure*}[t]
\centering
\includegraphics[width=\textwidth]{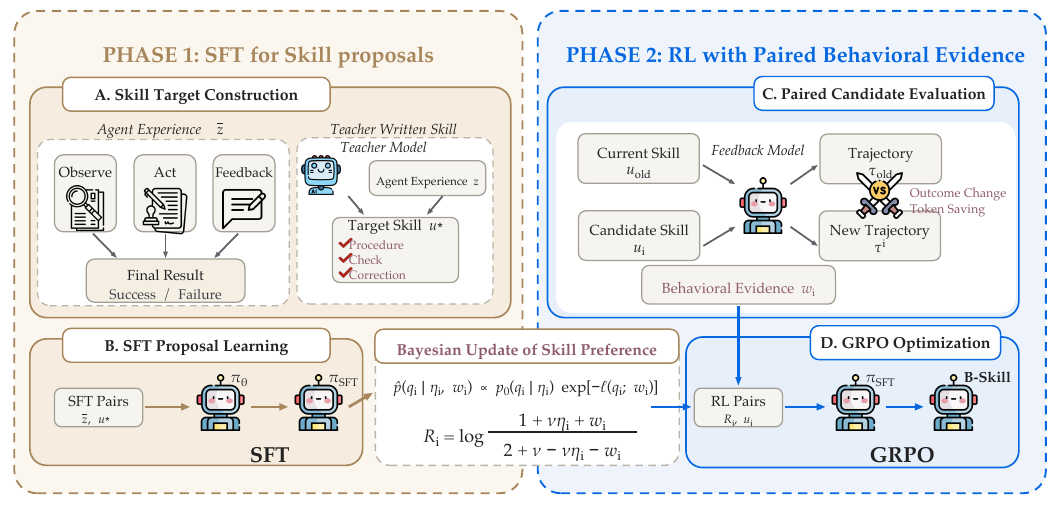}
\caption{Overview of \bskill{}. SFT learns valid skill proposals. RL uses the same feedback model to compare each candidate with the recorded behavior on the source task and updates only $\pi_\theta$. At inference, one skill is generated or revised without candidate executions.}
\label{fig:method_overview}
\end{figure*}

\subsection{SFT for Learning Skill Proposals}
The supervised data contain pairs $(\bar z,u^\star)$ written by a teacher model under a fixed skill schema.
Creation targets specify an initial skill, while revision targets keep useful procedures and add corrections from the new trajectory, so both express procedures and checks intended for reuse on tasks of the same type.
We train $\pi_\theta$ with standard maximum likelihood over output tokens.
\rev{A deterministic parser enforces the fixed skill schema $\mathcal{S}$.}

After SFT we keep the checkpoint $\pi_{\mathrm{SFT}}$ fixed.
For an RL candidate $u_i$, let $s_i$ be its mean log probability per output token under this checkpoint, so a candidate that follows the patterns learned during SFT receives a higher value.
We standardize this value with statistics estimated once from SFT examples.
With the logistic function $\sigma(\cdot)$ and a small constant $\varepsilon>0$, we obtain the SFT prior score
\begin{equation}
\label{eq:sft-compatibility}
\eta_i
=\sigma\!\left(
\frac{s_i-\mu_{\mathrm{SFT}}}
{\sigma_{\mathrm{SFT}}+\varepsilon}
\right).
\end{equation}
This score provides a weak initial preference and does not measure task success.

\newcommand{\resultpm}[2]{%
  {\fontsize{10}{10}\selectfont #1}%
  \kern1.5pt%
  {\fontsize{9}{9}\selectfont\textpm\kern1.5pt#2}%
}
\newcommand{\bestresult}[2]{%
  {\fontsize{10}{10}\selectfont\textbf{#1}}%
  \kern1.5pt%
  {\fontsize{9}{9}\selectfont\textpm\kern1.5pt#2}%
}
\makeatletter
\newcommand{\fullrowshade}{%
  \smash{\rlap{%
    \raisebox{-\dp\@arstrutbox}{%
      \color{gray!12}%
      \rule{\linewidth}{\dimexpr\ht\@arstrutbox+\dp\@arstrutbox\relax}%
    }%
  }}%
}
\makeatother
\newcommand{\mainresultstable}{%
\begin{table*}[t]
\color{deepRose}
\centering
\small
\setlength{\tabcolsep}{0pt}
\renewcommand{\arraystretch}{1.00}
\begin{tabular*}{\textwidth}{@{\extracolsep{\fill}}lcccccccc@{}}
\toprule
\multirow{3}{*}{Method}
& \multicolumn{2}{c}{ALFWorld}
& \multicolumn{6}{c}{SearchQA} \\
\cmidrule(lr){2-3}
\cmidrule(lr){4-9}
& \multicolumn{2}{c}{Success}
& \multicolumn{2}{c}{NQ}
& \multicolumn{2}{c}{HotpotQA}
& \multicolumn{2}{c}{\textbf{Avg.}} \\
\cmidrule(lr){2-3}
\cmidrule(lr){4-5}
\cmidrule(lr){6-7}
\cmidrule(lr){8-9}
& Gemma & Qwen & Gemma & Qwen & Gemma & Qwen & Gemma & Qwen \\
\midrule
Base Model & \resultpm{32.5}{0.9} & \resultpm{25.3}{1.0} & \resultpm{21.2}{0.7} & \resultpm{20.1}{0.1} & \resultpm{34.8}{0.2} & \resultpm{23.8}{0.9} & \resultpm{28.0}{0.5} & \resultpm{22.0}{0.5} \\
Trajectory Prompt & \resultpm{35.1}{1.3} & \resultpm{28.4}{1.2} & \resultpm{20.6}{0.8} & \resultpm{20.8}{0.3} & \resultpm{36.2}{0.7} & \resultpm{25.2}{0.8} & \resultpm{28.4}{0.5} & \resultpm{23.0}{0.4} \\
Prompted LLM Skill & \resultpm{47.8}{1.2} & \resultpm{39.7}{1.0} & \bestresult{39.6}{0.7} & \bestresult{41.5}{0.5} & \resultpm{44.0}{0.8} & \resultpm{42.5}{0.7} & \resultpm{41.8}{0.5} & \resultpm{42.0}{0.4} \\
SkillRL & \resultpm{59.2}{1.1} & \resultpm{61.7}{0.9} & \resultpm{33.8}{0.6} & \resultpm{39.8}{0.4} & \resultpm{43.6}{0.7} & \resultpm{44.4}{0.7} & \resultpm{38.7}{0.4} & \resultpm{42.1}{0.4} \\
D2Skill & \resultpm{62.9}{0.9} & \resultpm{65.9}{0.9} & \resultpm{35.2}{0.7} & \resultpm{40.7}{0.4} & \resultpm{45.1}{0.6} & \resultpm{45.7}{0.6} & \resultpm{40.2}{0.4} & \resultpm{43.2}{0.3} \\
\midrule
\bskill{} (SFT Only) & \resultpm{55.3}{1.1} & \resultpm{56.8}{0.9} & \resultpm{32.4}{0.6} & \resultpm{37.5}{0.5} & \resultpm{42.2}{0.8} & \resultpm{41.9}{0.8} & \resultpm{37.3}{0.4} & \resultpm{39.7}{0.4} \\
\bskill{}$^\dagger$ & \resultpm{58.0}{1.0} & \resultpm{60.2}{0.8} & \resultpm{33.5}{0.5} & \resultpm{39.3}{0.4} & \resultpm{43.3}{0.7} & \resultpm{43.9}{0.7} & \resultpm{38.4}{0.4} & \resultpm{41.6}{0.4} \\
\fullrowshade\bskill{} & \bestresult{66.4}{0.7} & \bestresult{69.4}{0.7} & \resultpm{37.1}{0.5} & \resultpm{41.2}{0.3} & \bestresult{47.7}{0.6} & \bestresult{48.4}{0.5} & \bestresult{42.4}{0.3} & \bestresult{44.8}{0.3} \\
\bottomrule
\end{tabular*}
\caption{\rev{ALFWorld success and SearchQA accuracy in percent, mean $\pm$ standard deviation (SD) over three runs. Gemma and Qwen denote Gemma-4-12B-it and Qwen3-4B. ALFWorld uses the matched re-evaluation for SkillRL, D2Skill, and full \bskill{}, while the other five rows keep the original aggregate results. The dagger marks outcome-only RL.}}
\label{tab:main_results}
\end{table*}
}

\newcommand{\webshopresultstable}{%
\begin{table}[t]
\centering
\small
\setlength{\tabcolsep}{0pt}
\renewcommand{\arraystretch}{1.00}
\begin{tabular*}{\columnwidth}{@{\extracolsep{\fill}}lcccc@{}}
\toprule
\multirow{2}{*}{Method}
& \multicolumn{2}{c}{Gemma-4-12B-it}
& \multicolumn{2}{c}{Qwen3-4B} \\
\cmidrule(lr){2-3}
\cmidrule(lr){4-5}
& Score & Succ. & Score & Succ. \\
\midrule
Base Model & \resultpm{48.5}{0.9} & \resultpm{23.6}{1.0} & \resultpm{35.2}{0.2} & \resultpm{12.7}{1.3} \\
Trajectory Prompt & \resultpm{40.4}{1.0} & \resultpm{20.8}{1.1} & \resultpm{34.6}{0.5} & \resultpm{14.5}{1.2} \\
Prompted LLM Skill & \resultpm{42.9}{1.1} & \resultpm{21.9}{1.0} & \resultpm{52.6}{0.4} & \resultpm{34.6}{1.0} \\
SkillRL & \rev{\resultpm{70.2}{0.9}} & \rev{\resultpm{46.3}{0.8}} & \rev{\resultpm{68.5}{0.8}} & \rev{\resultpm{44.5}{0.7}} \\
D2Skill & \rev{\resultpm{73.4}{0.7}} & \rev{\resultpm{50.1}{0.7}} & \rev{\resultpm{72.3}{0.7}} & \rev{\resultpm{50.0}{0.6}} \\
    \noalign{\vskip 1pt}
    \hdashline
    \noalign{\vskip 1pt}
\bskill{} (SFT Only) & \resultpm{66.8}{0.9} & \resultpm{41.9}{0.8} & \resultpm{64.5}{0.9} & \resultpm{39.6}{0.7} \\
\bskill{}$^\dagger$ & \resultpm{69.7}{0.8} & \resultpm{45.2}{0.7} & \resultpm{67.9}{0.8} & \resultpm{43.3}{0.6} \\
\fullrowshade\bskill{} & \bestresult{77.8}{0.6} & \bestresult{53.6}{0.5} & \bestresult{76.9}{0.6} & \bestresult{54.6}{0.4} \\
\bottomrule
\end{tabular*}
\caption{WebShop results, mean $\pm$ SD over three seeds. \rev{Score is the original mean task score and Succ. is success rate in percent, taken from the separate matched re-evaluation for SkillRL, D2Skill, and full \bskill{}.}}
\label{tab:webshop_results}
\end{table}
}

\subsection{RL with Bayesian Updating}
\rev{For each input $\bar z$, $\pi_\theta$ samples $K$ candidates $u_i\sim\pi_\theta(\cdot\mid\bar z)$ with $i=1,\ldots,K$.
The same feedback model executes the same source task instance with each valid candidate, producing trajectory $\tau_i$, outcome $y_i^m=y(\tau_i)$, and execution cost $C_i^m=C(\tau_i)$.
The recorded trajectory under the current skill supplies the reference outcome $y_{\mathrm{old}}^m$ and cost $C_{\mathrm{old}}^m$, and for creation the execution without skill guidance serves as this reference.}

\rev{We first measure the outcome change $\Delta_i^y=y_i^m-y_{\mathrm{old}}^m$ and the two preservation indicators $g_i^+=y_i^m y_{\mathrm{old}}^m$ and $g_i^-=(1-y_i^m)(1-y_{\mathrm{old}}^m)$.}
We clip the relative token saving $(C_{\mathrm{old}}^m-C_i^m)/\max(C_{\mathrm{old}}^m,1)$ to $[-1,1]$ and denote it by $c_i$.
The paired behavioral evidence is
\begin{equation}
\label{eq:pairwise-evidence}
w_i
=\frac{1+\Delta_i^y}{2}
+\frac{1}{4}g_i^+c_i
-\frac{1}{4}g_i^-.
\end{equation}
Thus $w_i$ lies in $[0,1]$.
The coefficients place repair at one and regression at zero, limit the cost adjustment to joint success, and place persistent failure below the neutral midpoint.

We next combine the paired evidence with the SFT prior score from Eq.~\ref{eq:sft-compatibility}.
Let $q_i$ in $(0,1)$ be the latent probability that candidate $u_i$ is preferred under the composite criterion encoded by $w_i$, which is not a calibrated probability that the candidate will solve a new task.
We place a weak $\operatorname{Beta}(1+\nu\eta_i,1+\nu(1-\eta_i))$ prior on $q_i$, where $\eta_i$ sets its direction and $\nu$ controls its strength, and following generalized Bayesian updating we treat $w_i$ as one soft observation~\cite{bissiri2016general}.
The updated parameters are therefore $1+\nu\eta_i+w_i$ and $2+\nu-\nu\eta_i-w_i$.
We use the log odds of the updated mean as the candidate reward
\begin{equation}
\label{eq:bskill-reward}
R_i
=\log
\frac{1+\nu\eta_i+w_i}
{2+\nu-\nu\eta_i-w_i}.
\end{equation}
The log odds are zero at indifference and preserve the ordering of the updated preference.
We set $\nu$ in $[0,1)$ so that paired evidence outweighs the directional SFT prior, which makes repairs positive and regressions negative for every $\eta_i$.
Candidates outside $\mathcal{S}$ receive the fixed reward $-\rho$ with $\rho>0$.
The derivation and reward properties are provided in the supplementary material.

\rev{Starting from $\pi_{\mathrm{SFT}}$, we optimize $\pi_\theta$ with standard GRPO using $R_i$ as the sequence-level reward~\cite{shao2024deepseekmath, guo2025deepseekr1}.
The SFT checkpoint also serves as the reference policy.
The supplementary material gives the standard GRPO objective.
Candidate executions are used only during RL training.
At inference the trained LLM generates one skill from $\bar z$ without executing candidates for selection.
For iterative updates, each generated skill serves as the subsequent $u_{\mathrm{old}}$, together with a trajectory from a new related task. The updated skill is then evaluated on a distinct task $x'$ of the same type.}

\rev{\FloatBarrier}

\rev{\section{Experiments}
\label{sec:experiments}}

\rev{\mainresultstable
\webshopresultstable}

\subsection{Experimental Setup}
\rev{\label{subsec:experimental_setup}}

\paragraph{Models and baselines.}
We initialize $\pi_\theta$ from Qwen2.5-7B~\cite{qwen2025qwen25} and use Qwen3.6-27B~\cite{qwenteam2026qwen36} and Gemma-4-31B-it as fixed feedback models.
We evaluate the resulting skills with Qwen3-4B and Gemma-4-12B-it, neither of which provides training feedback.
We compare \bskill{} with Base Model, Trajectory Prompt, Prompted LLM Skill generated by DeepSeek-V4-Flash, SkillRL, and D2Skill.
We also report \bskill{} SFT Only and \bskill{} with outcome reward to isolate the effects of RL and of the proposed reward.
\rev{For SkillRL and D2Skill we keep their skill construction and retrieval but evaluate both with the same fixed executors. The 7B generator is trained once and shared by every executor, so the methods differ only in the guidance given to a fixed model. Supplement Sec.~A lists the training and evaluation budgets.}

\paragraph{Evaluation.}
We evaluate each skill on a held-out task of the same type as, but distinct from, its source task.
\rev{We report success rate on ALFWorld~\cite{shridhar2021alfworld}, score and success rate on WebShop~\cite{yao2022webshop}, and answer accuracy on SearchQA~\cite{xia2026skillrl}, which reports the NQ~\cite{kwiatkowski2019natural} single-hop subset, the HotpotQA~\cite{yang2018hotpotqa} multi-hop subset, and their average.}
\rev{Unless stated otherwise we report means and standard deviations over three runs. The matched comparison pairs every method on the same seeds and held-out tasks within a run, so a difference reflects the guidance rather than the task sample.}

\subsection{Main Results}
\rev{\label{subsec:main_results}}

\textbf{\bskill{} improves performance across models and task families.}
\rev{The full method reaches the highest aggregate score for both executors on ALFWorld, WebShop, and SearchQA, as Tables~\ref{tab:main_results} and~\ref{tab:webshop_results} show. The exception is the NQ subset, where the prompted skill written once by DeepSeek-V4-Flash stays ahead, and SearchQA still favors \bskill{} once HotpotQA is averaged in.}
\rev{SFT improves the skill proposals and paired-reward RL improves their utility without updating the executor.}

\textbf{A fixed skill does not have a stable effect across models.}
\rev{On the same WebShop tasks, one fixed prompted skill lifts the Qwen mean score well above its no-skill level but pushes the Gemma score below it. Identical guidance is therefore not neutral across executors. Conditioning on the executor's own trajectory lets the generator correct that executor's failures without discarding procedures that already work, and Figure~\ref{fig:source_model_behavior} tests this reading by exchanging the two trajectories.}
\rev{The gain is not a side effect of extra context. Even when DeepSeek-V4-Flash receives each executor's trajectory, output schema, and one-call budget, \bskill{} keeps a lead of about seven points on both executors, as supplement Sec.~G reports.}

\rev{\textbf{Paired behavioral evidence is more selective than outcome reward alone.}
Outcome reward improves over \bskill{} SFT Only, so RL is useful, and the full method improves further under the same setup, so the proposed reward is a better learning signal.
The advantage comes from comparing behavioral change rather than rewarding candidate success alone.
Outcome reward treats a repair like preserved success and a regression like persistent failure, so it cannot tell whether the candidate caused the improvement.
Our reward compares candidate and current skills on the same source task with the same feedback model, rewards repair, penalizes regression, and credits token savings only when correctness is preserved, while the SFT prior keeps proposals reasonable.
These signals teach the model when to revise guidance and when to preserve it, and Figure~\ref{fig:reward_mechanism} and Table~\ref{tab:reward_ablation} test the resulting effects.}

\textbf{Unstructured trajectories alone do not provide reliable guidance.}
\rev{On WebShop, giving Gemma its raw trajectory lowers success below the no-skill baseline, while a skill generated from the same history by the SFT checkpoint nearly doubles that baseline. The history helps once it is distilled into checks and procedures, not when it is appended to the prompt as text.}

\rev{\textbf{The generator transfers to multi-step tool use and to a new model family.}
We train and construct skills only on the AppWorld~\cite{trivedi2024appworld} training split. On Test-Normal, \bskill{} solves more tasks than same-trajectory prompting and more than doubles the number of fully solved scenarios, which require all three tasks in a scenario to succeed. These are held-out tasks within AppWorld, not an unseen environment.
On WebShop the same generator also improves a model family absent from training. With Llama-3.1-8B-Instruct~\cite{grattafiori2024llama3}, it raises success over the same-trajectory prompt by about six and a half points across three paired runs without retraining.}

\begin{table}[tb]
\centering\small\color{deepRose}
\begin{tabular*}{\columnwidth}{@{\extracolsep{\fill}}lrr@{}}
\toprule
Method & Tasks (\%) & Scenarios (\%) \\
\midrule
Base Model & 14.29 & 3.57 \\
Same-trajectory prompt & 21.43 & 7.14 \\
SkillRL adaptation & 23.81 & 8.93 \\
\bskill{} (SFT Only) & 22.62 & 8.93 \\
\bskill{} & \textbf{30.95} & \textbf{16.07} \\
\bottomrule
\end{tabular*}
\caption{\rev{AppWorld Test-Normal with Qwen3-4B, one run over 168 tasks in 56 scenarios, reported in percent. A scenario succeeds only if all three tasks succeed.}}
\label{tab:appworld-main}
\end{table}

\rev{\section{Analysis}
\label{sec:analysis}}

\subsection{Model Adaptation from Trajectory and Evidence}
\rev{\label{subsec:source_model_behavior}}

\begin{figure}[t]
\centering
\includegraphics[width=\columnwidth]{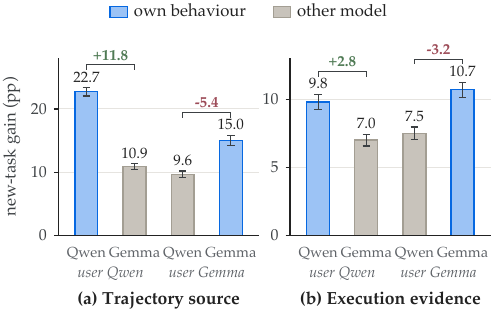}
\caption{\rev{Effect of matching the source to the skill user. Panel a shows the gain over no trajectory and panel b the candidate selection from execution evidence. Brackets compare sources for the same user, and error bars show one sample SD over three evaluations.}}
\label{fig:source_model_behavior}
\end{figure}

\rev{\textbf{A model's own behavior is useful at two separate points. Its trajectory guides what skill to write, while its executions show which candidate works.}
We test the two points separately, using Qwen3-4B and Gemma-4-12B-it for trajectories and Qwen3.6-27B and Gemma-4-31B-it for executions.
In the trajectory test, Qwen and Gemma solve the same source task and produce two trajectories.
The trained LLM generates one skill from each trajectory without receiving a model name.
We give both skills to Qwen on the same new tasks and repeat the comparison with Gemma, so the four bars in Figure~\ref{fig:source_model_behavior}a cover every combination of trajectory source and skill user.
In the execution test, a shared candidate set is ranked by the reward of each feedback model, and both selected skills are again evaluated on both users, so Figure~\ref{fig:source_model_behavior}b changes only the model that supplies the evidence.}

\rev{In both tests, evidence from Qwen is better when Qwen uses the skill, and evidence from Gemma is better when Gemma uses it.
This reversal rules out the simpler explanation that one model always provides better evidence.
\textbf{The useful evidence is the behavior of the model that will use the skill, not the behavior of a generally stronger model.}}

\rev{Two trajectories from the same WebShop task show the two outcomes. Asked for a stone-gray TV console within budget, Qwen kept reopening an overpriced item that broke the price constraint and never left the loop. Its skill turns that failure into a procedure, marking a rejected item as visited and moving to the next page. Gemma had already reached the right product, so its skill keeps the size, color, storage, and price checks and the pagination step that produced the purchase, as supplement Sec.~F shows. The same generator either repairs a broken procedure or preserves a working one, depending on whose trajectory it reads.}

\subsection{Training Evidence Predicts New Task Utility}
\rev{\label{subsec:reward_transfer}}

\begin{figure}[t]
\centering
\includegraphics[width=\columnwidth]{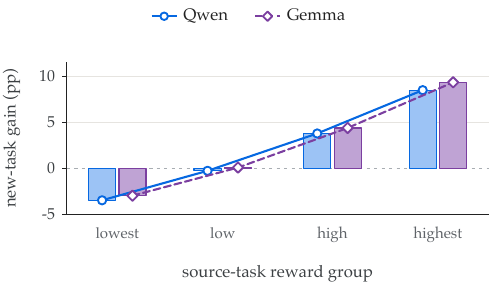}
\caption{Transfer of source task reward. Candidates are ranked by the \bskill{} reward and grouped into four adjacent pairs from lowest to highest. Bars show the mean gain on five disjoint new tasks and lines connect the same values to emphasize the trend. The light dashed line marks zero gain.}
\label{fig:reward_transfer}
\end{figure}

\rev{\textbf{The source task reward orders candidates by their value on new tasks, which makes it a transfer signal rather than a score for replaying the source task.}
For each source trajectory we sample eight candidates and rank them only with the full source task reward.
Figure~\ref{fig:reward_transfer} averages each pair of adjacent ranks into four groups, and every candidate is then compared with the current skill on five disjoint tasks of the same type.
This separates the evidence used for ranking from the tasks used to measure transfer.}

Figure~\ref{fig:reward_transfer} shows the same monotonic pattern for both feedback models.
Low-reward candidates tend to harm new task performance, while higher-ranked candidates become steadily more useful.
The combined training evidence on one task therefore captures behavior that remains relevant beyond it, and the reward is best read as a ranking signal rather than a calibrated estimate of future gain.
\rev{Every model and task-family group shows a positive rank correlation, so the ordering is not an artifact of one setting. The relation is statistical rather than deterministic. Most source repairs also improve held-out tasks, but a recognizable minority do nothing or reduce performance, which is why we treat the reward as a ranking signal and analyze the failing cases in supplement.}

\subsection{Repeated Updating on New Tasks}
\rev{\label{subsec:repeated_updates}}

\begin{figure*}[t]
\begin{minipage}[t]{0.485\textwidth}
\vspace{0pt}
\centering
\includegraphics[width=\linewidth]{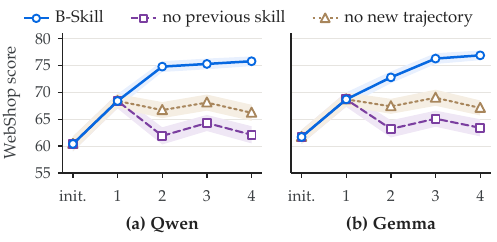}
\captionof{figure}{Performance across successive skill updates. All variants share the first update. Later controls omit the previous skill or reuse the first trajectory. Only the full method continues to improve. Bands show 95\% confidence intervals.}
\label{fig:repeated_updates}
\end{minipage}
\hfill
\begin{minipage}[t]{0.485\textwidth}
\vspace{0pt}
\centering
\includegraphics[width=\linewidth]{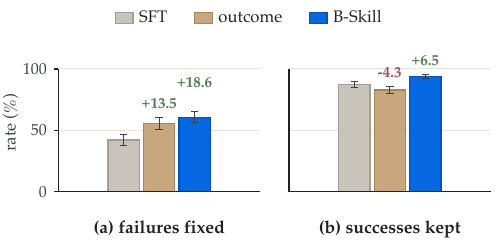}
\captionof{figure}{Selective effects of the full reward. Panel a shows the percentage of failures repaired by the candidate skill and panel b the percentage of successful cases preserved after the update. Higher is better in both cases. Red values indicate the gap to \bskill{}.}
\label{fig:reward_mechanism}
\end{minipage}
\end{figure*}

\rev{\textbf{Repeated updating accumulates experience only when the current skill preserves the past and a new trajectory adds information. The useful update horizon is therefore set by new behavior rather than by a fixed number of calls.}
We perform four updates with Qwen and Gemma.
After the shared first update, the full method receives the current skill and a trajectory from a new task, while the two controls remove one of these inputs and keep the update budget and evaluation tasks fixed.}

\rev{Figure~\ref{fig:repeated_updates} shows continued gains only for the full method.
Without the previous skill, later updates lose earlier corrections, and without a new trajectory, repeated evidence cannot direct the next change.
Qwen stabilizes after fewer useful updates than Gemma, so one update count need not suit every evaluation model.
The curves thus separate cumulative learning from repeated generation.}

\subsection{Behavioral Effects of the Full Reward}
\rev{\label{subsec:reward_effects}}

\rev{\textbf{Paired evidence makes updating selective because it teaches the model to fix failures without discarding guidance that already works.}
Outcome reward fixes more failures than SFT alone, as Figure~\ref{fig:reward_mechanism}a shows, but it also preserves fewer successful cases, as panel b shows, so success alone encourages overly broad changes.
The full reward performs best on both measures because it compares the outcomes under the current and candidate skills, and learns when existing guidance should change and when it should remain intact.}

\begin{table}[!t]
\centering
\small
\setlength{\tabcolsep}{0pt}
\renewcommand{\arraystretch}{1.00}
\begin{tabular*}{\columnwidth}{@{\extracolsep{\fill}}llcccc@{}}
\toprule
\multirow{2}{*}{Removed term}
& \multirow{2}{*}{Target metric}
& \multicolumn{2}{c}{Diagnostic}
& \multicolumn{2}{c}{Task score} \\
\cmidrule(lr){3-4}
\cmidrule(lr){5-6}
& & Full & w/o & Full & w/o \\
\midrule
SFT prior & Valid format (\%) $\uparrow$ & 96.2 & 82.8 & 77.4 & 68.4 \\
Failure penalty & Persistent failure (\%) $\downarrow$ & 39.3 & 50.8 & 77.4 & 71.8 \\
Token reward & Tokens per success in k $\downarrow$ & 6.3 & 7.5 & 77.4 & 77.2 \\
\bottomrule
\end{tabular*}
\caption{Ablations within the full reward, in percent unless stated otherwise. Arrows show the preferred direction.}
\label{tab:reward_ablation}
\end{table}

\rev{\textbf{Among the tested terms the SFT prior contributes most to task score, the persistent-failure penalty comes next, and the token term mainly improves efficiency.}
The comparison that isolates the reward mapping points the same way. With paired evidence, SFT scores, and training budgets held fixed, replacing a scaled linear reward with log odds improves WebShop success on both executors, as supplement Sec.~G reports. The two rewards order candidates identically and differ only in the gaps they assign, so the gain comes from how GRPO weights the group rather than from different evidence. The ablation thus separates what the model is told from how strongly it is pushed.}

\rev{\FloatBarrier}

\rev{\section{Related Work}}

\noindent\textbf{Skill learning for agentic reinforcement learning.}
Skill memories allow an agent to reuse procedures distilled from earlier trajectories rather than replay raw experience~\cite{wang2023voyager, anthropic2025agentskills}.
SkillRL builds a hierarchical skill bank, retrieves general and task specific guidance, and recursively evolves the bank with the agent policy during RL~\cite{xia2026skillrl}.
D2Skill maintains task and step skills and uses paired rollouts with and without skills to estimate skill value and update both the bank and the policy~\cite{tu2026d2skill}.
These methods improve an agent together with its evolving memory.
\rev{MetaFlows~\cite{fan2025metaflows} rewards a workflow for solving subtasks and reusing operations. Our reward instead compares the same executor before and after a skill revision.}
\bskill{} instead trains a separate LLM to generate or revise a skill from the trajectory of the model that will use it, while leaving that model unchanged.

\rev{\noindent\textbf{Skill generation and revision for different models.}
Methods that learn from trajectories turn successful experience, failure feedback, or reconstructed behavior into reusable skill artifacts, while text optimizers revise a skill through repeated execution and diagnosis~\cite{ma2026skillgen, ni2026trace2skill, yu2026skilladaptor, yang2026skillopt, wang2026skillgrad}.
However, generated skills can produce inconsistent or negative gains even when their text appears reasonable~\cite{li2026skillsbench, zhou2026skillgenbench}.
Their value can also depend on the model that follows them.
MASA represents model capability explicitly, while SkVM compiles skills for a particular model and execution setting~\cite{yu2026masa, chen2026skvm}.
\bskill{} instead learns this dependence from behavior without requiring a model name or a written capability profile.
SFT teaches one LLM to generate and revise valid skills, while RL compares the old and candidate skills on the same source task using the same feedback model.
Generalized Bayesian updating combines the SFT prior with paired behavioral evidence so that the reward distinguishes repair, preservation, regression, and persistent failure~\cite{bissiri2016general}.
After training, the LLM produces one skill directly from an available trajectory without candidate execution or selection at inference.}

\rev{\section{Conclusion}}

In this work, we study how to train an LLM to generate new skills and revise existing ones for LLM agents with different behavior.
\bskill{} uses generalized Bayesian updating to combine an SFT prior with paired evidence from the same source task and turns the resulting posterior preference into an RL reward.
\rev{At inference, the generator produces one skill without candidate executions. Its skills improve aggregate performance across task families without updating the executor.}
Our analyses validate model trajectories, source task executions, and reward terms, and show that repeated updating requires prior skills and new evidence.

\clearpage
\section*{\rev{Ethical Statement}}
\rev{\bskill{} uses public research benchmarks under their original licences and adds no human annotation; the supervised targets are written by the language models themselves, and no personally identifying information is collected. All runs take place in the official simulated environments, so no real account, purchase, or external service is touched. Skills distilled from interaction histories may retain details of those trajectories, so sensitive content should be removed and irreversible actions should require confirmation before deployment. Task success measures goal completion inside a benchmark harness, not whether an action is authorized or safe, and our results do not establish deployment readiness.}
\bibliography{ref}

\end{document}


\begin{center}
{\Large\bfseries Appendix Contents}
\end{center}
\vspace{1pt}
\vspace{3pt}

\tocA{appendix:experimental-details}{Experimental Details}
\tocA{appendix:reward-properties}{Proofs and Reward Properties}
\tocA{appendix:optimization}{SFT Compatibility and Optimization Details}
\tocA{appendix:nu-sensitivity}{Sensitivity to the SFT Prior Strength}
\tocA{appendix:prompt-templates}{Prompt Templates}
\tocA{appendix:cases}{Skills from Different Model Trajectories}
\tocA{appendix:matched-comparisons}{Matched Reward and Baseline Comparisons}
\tocA{appendix:broader-evaluation}{Broader Task and Model Evaluation}
\tocA{appendix:statistical-reliability}{Statistical Reliability and Repeated Evaluations}
\tocA{appendix:transfer-failures}{When Source Repairs Do Not Transfer}
\vspace{3pt}
\vspace{5pt}

\raggedbottom
\setcounter{secnumdepth}{2}
\setcounter{subsection}{0}
\renewcommand{\thesubsection}{\Alph{subsection}}

\subsection{Experimental Details}
\rev{\label{appendix:experimental-details}}

\paragraph{Models and training data.}
\rev{We initialize $\pi_\theta$ from Qwen2.5-7B~\cite{qwen2025qwen25} and update all parameters during SFT and RL.
Qwen3.6-27B~\cite{qwenteam2026qwen36} and Gemma-4-31B-it~\cite{gemmateam2026gemma4} serve as fixed feedback models and are never updated.
For every RL context, the model that produced the recorded trajectory also executes all candidate skills on the same source task.
To separate trajectory collection from target writing, Qwen writes the supervised targets for Gemma trajectories and Gemma writes those for Qwen trajectories.
The models act as teachers when constructing SFT targets and as feedback models when executing RL candidates.
We use 9,570 SFT pairs, of which 5,053 are creation targets and 4,517 are revision targets.
The 10,472 RL contexts cover 7,472 trajectories from WebShop~\cite{yao2022webshop}, AppWorld~\cite{trivedi2024appworld}, and the telecom domain of $\tau^2$-Bench~\cite{barres2025tau2bench}, together with 3,000 trajectories from the training splits of NQ~\cite{kwiatkowski2019natural} and HotpotQA~\cite{yang2018hotpotqa}.}

\paragraph{Data separation.}
WebShop provides 10,587 training, 1,000 development, and 500 test instructions~\cite{yao2022webshop}.
All WebShop contexts used for SFT and RL come from the training split, the development split is used only for hyperparameter analysis, and main results are reported only on the test split.
No test instruction or outcome is used for training or model selection.
Because the product catalog is shared across splits, this setting measures transfer to unseen instructions rather than unseen products.
The ALFWorld source tasks are disjoint from its evaluation tasks, and the NQ and HotpotQA questions used for RL do not overlap with those used for evaluation.
\rev{AppWorld training and skill construction use only its training split, and Test-Normal is reserved for the final evaluation in Appendix~\ref{appendix:broader-evaluation}.}

\paragraph{Baseline configurations.}
Base Model runs the agent without a skill document, while Trajectory Prompt supplies the same compacted source trajectory used as input to \bskill{}.
For each WebShop source task, Prompted LLM Skill asks DeepSeek-V4-Flash~\cite{deepseekai2026deepseekv4} to generate one skill once, and we reuse that text unchanged for Qwen and Gemma.
For SkillRL~\cite{xia2026skillrl} and D2Skill~\cite{tu2026d2skill} we reproduce their skill construction and retrieval while keeping the evaluation models fixed, so all methods differ in the guidance supplied to the same model rather than in the model parameters.
\rev{The published SkillRL ALFWorld setting uses Qwen2.5-7B-Instruct and ALFWorld-specific training data, whereas our generator learns from mixed-task data and is evaluated with different executors, so its published score and our adaptation score describe different configurations rather than a direct comparison.}
We also report \bskill{} SFT Only, which stops after supervised training, and \bskill{} with outcome reward, which starts from the same checkpoint and uses the same GRPO configuration but replaces the reward with candidate success $R_i=y_i^m$.

\paragraph{Training configuration.}
We perform full-parameter SFT with ms-swift~\cite{zhao2025swift} and GRPO with verl~\cite{sheng2025hybridflow}.
SFT runs for one epoch at a learning rate of $10^{-5}$ in bfloat16 with a warmup ratio of 0.03 and an effective gradient accumulation of eight steps.
GRPO uses AdamW at a learning rate of $10^{-6}$ with a clipping range of 0.2 and a reference KL coefficient of 0.001.
It runs for 200 global steps with batch size 16, $K=8$ candidate skills per input, sampling temperature 1.0, top-$p$ 1.0, and a maximum response length of 4096.
The SFT prior strength is $\nu=0.2$, the invalid-format penalty is $\rho=1.0$, and the SFT score standardization constant is $\varepsilon=0.01$.
Appendix~\ref{appendix:nu-sensitivity} reports the sensitivity to $\nu$.
SFT and RL use eight NVIDIA A100 GPUs.
\rev{The 27B and 31B feedback models each occupy two additional A100s. Only the 7B skill generator is trained, and the same generator serves all evaluation models without model-specific retraining.}

\paragraph{Evaluation protocol.}
We use Gemma-4-12B-it~\cite{gemmateam2026gemma4} and Qwen3-4B~\cite{yang2025qwen3} as evaluation models, and neither provides feedback during training.
Each evaluation model first produces a trajectory on a source task, the trained LLM generates or revises a skill from it, and the same model follows the skill on a distinct task of the same type.
Evaluation models stay fixed and are evaluated without explicit thinking traces.
We report success rate on ALFWorld~\cite{shridhar2021alfworld}, average score and success rate on WebShop, and answer accuracy on NQ and HotpotQA.
An environment or answer verifier supplies the binary outcome used by the reward, while the continuous WebShop score is used only for evaluation, and only a final score of 1 counts as a successful WebShop outcome.
The execution cost $C$ counts action-generation completion tokens for the recorded and candidate trajectories.
All methods share the agent harness, action projection, decoding budget, and task seeds within each environment, and both skill generation and agent execution use temperature 0.4 during evaluation.
\rev{The matched baseline re-evaluation uses 134 ALFWorld or 500 WebShop tasks per run and reports the mean and sample standard deviation over three runs. The additional AppWorld evaluation is one run over 168 tasks in 56 scenarios. Original RL executions of old and candidate skills use matched seeds with temperature 0.6 and top-$p$ 0.95, while candidate generation keeps the 1.0 sampling settings above. The repeated check in Appendix~\ref{appendix:statistical-reliability} uses seeds 0, 1, and 2.}

\rev{\textbf{Choice of benchmarks and models.}
ALFWorld and WebShop test interactive decision making, NQ and HotpotQA test retrieval and multi-hop reasoning, and the baselines cover direct prompting, skill generation, and skill retrieval.
Different feedback and evaluation checkpoints test model transfer, and Llama adds a previously unused family.}

\subsection{Proofs and Reward Properties}
\rev{\label{appendix:reward-properties}}

\paragraph{Role of source task evidence.}
\rev{The paired execution holds the task and feedback model fixed and changes only the skill supplied to that model.
It therefore measures observed behavioral change on the source task, not expected gain on unseen tasks.
\bskill{} uses this comparison as a training signal under the assumption that procedures and failure patterns transfer within a task type.
The source-to-new-task analysis in the main paper tests this relation empirically.}

\paragraph{Insufficiency of outcome-only rewards.}
\rev{If a reward depends only on the candidate outcome, then $r(a,b)=f(b)$ for every reference outcome $a$.
Both repair $(0,1)$ and preserved success $(1,1)$ therefore receive $f(1)$, and both regression $(1,0)$ and persistent failure $(0,0)$ receive $f(0)$.
The reward cannot distinguish the two cases within either pair.}

\paragraph{Bounds of paired behavioral evidence.}
Substituting the four binary outcome pairs into the paired-evidence definition from the main paper gives $w_i=1$ when $(y_{\mathrm{old}}^m,y_i^m)=(0,1)$, $w_i=0$ when $(y_{\mathrm{old}}^m,y_i^m)=(1,0)$, $w_i=\frac{1}{2}+\frac{1}{4}c_i$ when $(y_{\mathrm{old}}^m,y_i^m)=(1,1)$, and $w_i=\frac{1}{4}$ when $(y_{\mathrm{old}}^m,y_i^m)=(0,0)$.
Since $c_i\in[-1,1]$, joint success gives $w_i\in[1/4,3/4]$ and every case lies in $[0,1]$.
The efficiency term is active only in the joint success case.

\paragraph{Derivation of the Bayesian update.}
\rev{We set $\alpha_i^0=1+\nu\eta_i$ and $\beta_i^0=1+\nu(1-\eta_i)$, so the weak prior is $p_0(q_i\mid\eta_i)\propto q_i^{\alpha_i^0-1}(1-q_i)^{\beta_i^0-1}$.
For the soft preference loss $\ell(q_i;w_i)=-w_i\log q_i-(1-w_i)\log(1-q_i)$, the evidence term is $e^{-\ell(q_i;w_i)}=q_i^{w_i}(1-q_i)^{1-w_i}$.
The generalized Bayesian update gives $\widetilde p(q_i\mid\eta_i,w_i)=\operatorname{Beta}(q_i;\alpha_i^0+w_i,\beta_i^0+1-w_i)$, whose mean is $\mathbb{E}_{\widetilde p}[q_i\mid\eta_i,w_i]=(1+\nu\eta_i+w_i)/(3+\nu)$.
Its log odds are $\log\bigl(\mathbb{E}_{\widetilde p}[q_i\mid\eta_i,w_i]/(1-\mathbb{E}_{\widetilde p}[q_i\mid\eta_i,w_i])\bigr)=\log\frac{1+\nu\eta_i+w_i}{2+\nu-\nu\eta_i-w_i}=R_i$, which is the \bskill{} reward used in the main paper.}

\paragraph{Reward sign for repair and regression.}
\rev{For repair, $w_i=1$ and $R_i=\log\frac{2+\nu\eta_i}{1+\nu(1-\eta_i)}\geq\log\frac{2}{1+\nu}>0$.
For regression, $w_i=0$ and $R_i=\log\frac{1+\nu\eta_i}{2+\nu(1-\eta_i)}\leq\log\frac{1+\nu}{2}<0$.
Both inequalities hold for every $\eta_i\in[0,1]$ when $0\leq\nu<1$.}

\paragraph{Additional reward properties.}
\rev{Let $h_i=w_i+\nu\eta_i$.
The prior mean is $(1+\nu\eta_i)/(2+\nu)$ and lies strictly between $1/3$ and $2/3$ when $0\leq\nu<1$.
The \bskill{} reward becomes $R_i=\log(1+h_i)-\log(2+\nu-h_i)$.
It is strictly increasing in $w_i$ and is increasing in $\eta_i$ when $\nu>0$.
Its decision threshold is $R_i>0\Longleftrightarrow w_i+\nu\eta_i>(1+\nu)/2$.
Since $w_i,\eta_i\in[0,1]$, the reward is bounded by $-\log(2+\nu)\leq R_i\leq\log(2+\nu)$.
A format penalty $-\rho$ is therefore lower than every valid candidate reward whenever $\rho>\log(2+\nu)$.
The main setting $\nu=0.2$ and $\rho=1.0$ satisfies this sufficient condition.}

\rev{\textbf{Why logarithmic rewards.}
The log-odds reward and a linear function of $w_i+\nu\eta_i$ order candidates identically but assign different reward gaps, and thus different relative advantages within a GRPO group.
The information-matched comparison in Appendix~\ref{appendix:matched-comparisons} tests this mapping separately from the input evidence and SFT score.}

\subsection{SFT Compatibility and Optimization Details}
\rev{\label{appendix:optimization}}

\paragraph{Full SFT compatibility score.}
For candidate skill $u_i=(u_{i,1},\ldots,u_{i,L_i})$, the length-normalized SFT score is $s_i=\frac{1}{L_i}\sum_{t=1}^{L_i}\log\pi_{\mathrm{SFT}}(u_{i,t}\mid\bar z,u_{i,<t})$ and its standardized form is $\widetilde{s}_i=(s_i-\mu_{\mathrm{SFT}})/(\sigma_{\mathrm{SFT}}+\varepsilon)$ with $\eta_i=\sigma(\widetilde{s}_i)$.
We compute $\mu_{\mathrm{SFT}}$ and $\sigma_{\mathrm{SFT}}$ once from the length-normalized log probabilities of the supervised target responses in $\mathcal{D}_{\mathrm{SFT}}$ and keep them fixed throughout RL.

\paragraph{Schema validation.}
\rev{A candidate belongs to $\mathcal{S}$ only if a deterministic parser finds exactly one complete \texttt{<Skill>} block, all required fields, and no text outside the block.
All other outputs receive the format penalty $-\rho$.}

\paragraph{Standard GRPO objective.}
For the $K$ candidates sampled for one update context, \bskill{} standardizes the sequence-level rewards into the group advantage $\widehat{A}_i=(R_i-\mathrm{mean}(\{R_j\}_{j=1}^{K}))/(\mathrm{std}(\{R_j\}_{j=1}^{K})+\varepsilon)$.
The same advantage is applied to every token in candidate skill $u_i$.
Using $\pi_{\mathrm{SFT}}$ as the reference policy, $\pi_\theta$ minimizes the standard GRPO loss $L_{\mathrm{RL}}(\theta)=-\mathcal{J}_{\mathrm{GRPO}}(\theta,\{\bar z,u_i,\widehat{A}_i\}_{i=1}^{K},\pi_{\mathrm{SFT}})$.
The Bayesian prior score $\eta_i$ enters optimization through $R_i$, while $\pi_{\mathrm{SFT}}$ separately serves as the GRPO reference policy.

\subsection{Sensitivity to the SFT Prior Strength}
\rev{\label{appendix:nu-sensitivity}}

\begin{figure}[htbp]
\centering
\includegraphics[width=\columnwidth]{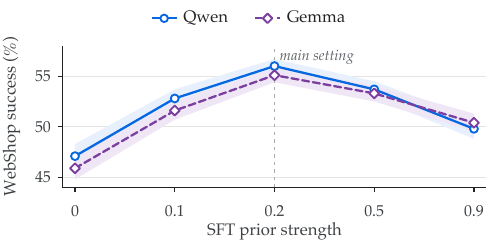}
\caption{WebShop development success as the SFT prior strength $\nu$ varies. Curves show the mean over three RL runs and shaded bands show one standard deviation. Each setting uses the same SFT checkpoint, RL data, training steps, and rollout budget.}
\label{fig:nu-sensitivity}
\end{figure}

\rev{\textbf{A moderate SFT prior gives the best balance between valid proposals and behavioral evidence.}
We retrain the RL stage for each value of $\nu$ and evaluate only on WebShop development tasks.
Both models improve from $\nu=0$, reach their maximum at the main setting $\nu=0.2$, and decline as the prior becomes stronger.
Performance remains high from $\nu=0.1$ to $0.5$, so the result does not depend on a narrow choice of this weight.
This shared trend is consistent with the \bskill{} reward.
A weak prior keeps proposals close to the SFT distribution, while a strong prior reduces the relative influence of observed behavioral change.}

\begin{revisionblock}
\paragraph{Behavioral coefficients.}
We additionally vary one coefficient at a time in $w_i=\tfrac12+a\Delta_i^y+(h-\tfrac12)g_i^+ +b g_i^+c_i-f g_i^-$.
The defaults $a=h=0.5$ and $f=b=0.25$ recover the paired-evidence equation in the main paper.
Each variant starts from the same SFT checkpoint and runs three independent RL runs with the remaining settings fixed.
Table~\ref{tab:coefficient-sensitivity} reports WebShop development success rather than test success.
No single coefficient dominates. Every variant stays within a few points of the default, so the reward does not hinge on one favorable combination.
What matters is the ordering of the terms, with repair and regression at the two ends of the evidence scale, rather than their exact weights.

\begin{table}[htbp]
\color{deepRose}
\centering
\small
\begin{tabular*}{\columnwidth}{@{\extracolsep{\fill}}lccc@{}}
\toprule
Changed term & Value & Qwen & Gemma \\
\midrule
Default & -- & $56.00\pm0.70$ & $55.10\pm0.70$ \\
$a$ & 0.30 & $54.50\pm0.92$ & $53.80\pm0.85$ \\
$a$ & 0.40 & $55.50\pm0.75$ & $54.60\pm0.80$ \\
$h$ & 0.40 & $55.30\pm0.75$ & $54.70\pm0.75$ \\
$h$ & 0.60 & $55.70\pm0.75$ & $54.50\pm0.85$ \\
$f$ & 0.125 & $55.40\pm0.75$ & $54.60\pm0.80$ \\
$f$ & 0.375 & $56.10\pm0.80$ & $55.00\pm0.70$ \\
$b$ & 0.125 & $56.10\pm0.70$ & $55.00\pm0.80$ \\
$b$ & 0.375 & $55.60\pm0.82$ & $54.80\pm0.80$ \\
\bottomrule
\end{tabular*}
\caption{\rev{Coefficient sensitivity. Development success in percent, mean $\pm$ sample SD over three RL runs. Only the listed coefficient changes.}}
\label{tab:coefficient-sensitivity}
\end{table}
\end{revisionblock}

\subsection{Prompt Templates}
\rev{\label{appendix:prompt-templates}}

\rev{The creation and updating templates below are used without modification in both training stages.
During SFT the assistant response is the teacher-written target, and during RL $\pi_\theta$ samples the response that the paired behavioral reward scores.
The compacted trajectory is produced deterministically and therefore requires no additional model prompt.}

\rev{For downstream evaluation, all methods share the same environment prompt and action syntax.
The displayed templates show the skill-conditioned form used after interaction history becomes available, the no-skill control removes the retrieved-experience block, and the first environment step uses the corresponding no-history form.
Explicit chain-of-thought instructions are omitted for both evaluation models.}

\rev{\begingroup
\newcommand{\prompttag}[1]{\texttt{<#1>}}
\newenvironment{promptblock}[1]{%
  \begin{mdframed}[
    nobreak=false,
    linecolor=black,
    linewidth=0.5pt,
    backgroundcolor=white,
    frametitle={#1},
    frametitlefont={\color{white}\bfseries},
    frametitlebackgroundcolor=black!75,
    frametitleaboveskip=4pt,
    frametitlebelowskip=4pt,
    innerleftmargin=6pt,
    innerrightmargin=6pt,
    innertopmargin=6pt,
    innerbottommargin=6pt,
    skipabove=7pt,
    skipbelow=7pt,
    splittopskip=6pt,
    splitbottomskip=6pt,
    everyline=true]
  \footnotesize
}{%
  \end{mdframed}
}

\begin{promptblock}{Prompt Template for Skill Creation}
\textbf{System:} You are a strict XML formatter. You must output final answer only.
Never explain your reasoning. Never output a thinking process. Never use Markdown.
Your entire response must begin with \prompttag{Skill} and end with \prompttag{/Skill}.

\vspace{0.6em}
\textbf{User:} Write one reusable B-Skill from this compacted trajectory.

\vspace{0.6em}
\textbf{Required exact format:}

\prompttag{Skill}\newline
\prompttag{name}short-lowercase-skill-name\prompttag{/name}\newline
\prompttag{description}One sentence describing when this skill should be used.\prompttag{/description}\newline
\prompttag{trigger}Describe the task state or user intent that should activate this skill.\prompttag{/trigger}\newline
\prompttag{procedure}\newline
1. First reusable action or reasoning step.\newline
2. Next step.\newline
3. Final verification step.\newline
\prompttag{/procedure}\newline
\prompttag{key\_checks}\newline
- What must be verified before acting.\newline
- What confirms progress.\newline
\prompttag{/key\_checks}\newline
\prompttag{avoid}\newline
- Mistake the agent made or could easily repeat.\newline
\prompttag{/avoid}\newline
\prompttag{finish}\newline
Describe when the agent should stop or ask the user.\newline
\prompttag{/finish}\newline
\prompttag{/Skill}

\vspace{0.6em}
\textbf{Hard constraints:}

- Output exactly one \prompttag{Skill} block.\newline
- No text before \prompttag{Skill}.\newline
- No text after \prompttag{/Skill}.\newline
- Name uses lowercase letters, numbers, and hyphens only.\newline
- If Outcome is success, write a shortcut that helps repeat the useful behavior.\newline
- If Outcome is failure, write a skill that prevents repeating the failure.

\vspace{0.6em}
\textbf{Compacted trajectory:} [Compacted Trajectory]
\end{promptblock}

\begin{promptblock}{Prompt Template for Skill Updating}
\textbf{System:} You are a strict XML formatter. You must output final answer only.
Never explain your reasoning. Never output a thinking process. Never use Markdown.
Your entire response must begin with \prompttag{Skill} and end with \prompttag{/Skill}.

\vspace{0.6em}
\textbf{User:} Revise the existing B-Skill using the new compacted trajectory.

\vspace{0.6em}
\textbf{Required exact format:}

\prompttag{Skill}\newline
\prompttag{name}short-lowercase-skill-name\prompttag{/name}\newline
\prompttag{description}One sentence describing when this skill should be used.\prompttag{/description}\newline
\prompttag{trigger}Describe the task state or user intent that should activate this skill.\prompttag{/trigger}\newline
\prompttag{procedure}\newline
1. First reusable action or reasoning step.\newline
2. Next step.\newline
3. Final verification step.\newline
\prompttag{/procedure}\newline
\prompttag{key\_checks}\newline
- What must be verified before acting.\newline
- What confirms progress.\newline
\prompttag{/key\_checks}\newline
\prompttag{avoid}\newline
- Mistake the agent made or could easily repeat.\newline
\prompttag{/avoid}\newline
\prompttag{finish}\newline
Describe when the agent should stop or ask the user.\newline
\prompttag{/finish}\newline
\prompttag{/Skill}

\vspace{0.6em}
\textbf{Hard constraints:}

- Output exactly one \prompttag{Skill} block.\newline
- No text before \prompttag{Skill}.\newline
- No text after \prompttag{/Skill}.\newline
- Preserve useful content from the existing Skill when the new trajectory supports it.\newline
- Correct, narrow, or remove old guidance when the new trajectory shows it is harmful or too broad.\newline
- If the new trajectory succeeds, add the reusable shortcut that helped.\newline
- If the new trajectory fails, add the avoidance rule that prevents repeating the failure.\newline
- Do not mention that you are updating a Skill.

\vspace{0.6em}
\textbf{Existing B-Skill:} [Existing B-Skill]

\vspace{0.6em}
\textbf{New compacted trajectory:} [Compacted Trajectory]
\end{promptblock}

\begin{promptblock}{Prompt Template for ALFWorld Evaluation}
\textbf{User:} You are an expert agent operating in the ALFRED Embodied Environment. Your task is to: [Task]

\vspace{0.6em}
\#\# Retrieved Relevant Experience

[Skill]

\vspace{0.6em}
\#\# Current Progress

Prior to this step, you have already taken [Step Count] step(s). Below are the most recent [History Length] observations and the corresponding actions you took: [Action History]

You are now at step [Current Step] and your current observation is: [Current Observation]

Your admissible actions of the current situation are: [Admissible Actions].

\vspace{0.6em}
Now it's your turn to take an action.
Choose one admissible action for the current step and return only \prompttag{action}your action\prompttag{/action}.
\end{promptblock}

\begin{promptblock}{Prompt Template for WebShop Evaluation}
\textbf{User:} You are an expert autonomous agent operating in the WebShop e-commerce environment.
Your task is to: [Task].

\vspace{0.6em}
\#\# Retrieved Relevant Experience

[Skill]

\vspace{0.6em}
\#\# Current Progress

Prior to this step, you have already taken [Step Count] step(s). Below are the most recent [History Length] observations and the corresponding actions you took: [Action History]

You are now at step [Current Step] and your current observation is: [Current Observation].

Your admissible actions of the current situation are:

[

[Available Actions]

].

\vspace{0.6em}
Now it's your turn to take one action for the current step.
Choose one admissible action for the current step and return only \prompttag{action}your action\prompttag{/action}.
\end{promptblock}

\begin{promptblock}{Prompt Template for SearchQA Evaluation}
\textbf{User:} You are an expert agent tasked with answering the given question step-by-step.
Your question: [Question]

\vspace{0.6em}
\#\# Retrieved Relevant Experience

[Skill]

\vspace{0.6em}
Prior to this step, you have already taken [Step Count] step(s). Below is the interaction history where \prompttag{search} \prompttag{/search} wrapped your past search queries and \prompttag{information} \prompttag{/information} wrapped the corresponding search results returned by the external search engine. History:
[Interaction History]

\vspace{0.6em}
Now it's your turn to respond for the current step.
Choose exactly one of the following actions and return only the tagged action:

(1) If you find you lack some knowledge, you can call a search engine to get more external information using format: \prompttag{search} your query \prompttag{/search}.

(2) If you have enough knowledge to answer the question confidently, provide your final answer within \prompttag{answer} \prompttag{/answer} tags, without detailed illustrations. For example, \prompttag{answer}Beijing\prompttag{/answer}.
\end{promptblock}

\endgroup
}

\rev{\textbf{Trajectory-conditioned prompt control.}
DeepSeek-V4-Flash receives the same source task, executor trajectory, optional old skill, and output schema as \bskill{}.
Both methods generate once with at most 4096 output tokens and no selection using held-out outcomes.
Unlike the original fixed-skill control, this prompt receives each executor's own trajectory.}

\subsection{Skills from Different Model Trajectories}
\rev{\label{appendix:cases}}

The following examples use two recorded trajectories from the same WebShop task.
They are included only to make the input-to-skill mechanism concrete.
\rev{The Qwen skill repairs a repeated-search failure, whereas the Gemma skill preserves successful constraint checks and pagination.}

\begin{mdframed}[
  nobreak=false,
  linecolor=black,
  linewidth=0.5pt,
frametitle={Case 1: Guidance from the Qwen Trajectory},
  frametitlefont={\color{white}\bfseries},
  frametitlebackgroundcolor=black!75,
  innerleftmargin=6pt,
  innerrightmargin=6pt,
  innertopmargin=6pt,
  innerbottommargin=6pt]
\footnotesize
\textbf{Shared task.}
Find a 60-inch floating TV console suitable for media storage, in stone gray, for less than \$220.

\rev{\textbf{Recorded trajectory.}
Qwen searches for the exact product description, opens a stone-gray console priced at \$224.89, returns to search, and then repeats the same search and product selection several times.
The run ends without success.}

\rev{\textbf{Skill.}
\textit{Avoid repeated search loops.}
Before revisiting a product, check every hard constraint, especially the price limit.
Mark a rejected product as visited.
If the same query returns the same invalid item, change the query or move to another result page rather than opening it again.}

\rev{\textbf{Post-skill execution.}
\texttt{search[60 floating tv console stone gray media storage under 220]}
$\rightarrow$ reject the \$224.89 item
$\rightarrow$ \texttt{click[next >]}
$\rightarrow$ inspect a 60-inch gray console priced at \$137.99
$\rightarrow$ \texttt{click[buy now]}.}
\end{mdframed}

\begin{mdframed}[
  nobreak=false,
  linecolor=black,
  linewidth=0.5pt,
frametitle={Case 2: Guidance from the Gemma Trajectory},
  frametitlefont={\color{white}\bfseries},
  frametitlebackgroundcolor=black!75,
  innerleftmargin=6pt,
  innerrightmargin=6pt,
  innertopmargin=6pt,
  innerbottommargin=6pt]
\footnotesize
\textbf{Shared task.}
The instruction is identical to Case 1.

\rev{\textbf{Recorded trajectory.}
Gemma includes the storage constraint in its query, inspects one unsuitable product, returns to the results, moves to the next page, and selects a 60-inch gray console priced at \$137.99.
The run reaches a successful purchase.}

\rev{\textbf{Skill.}
\textit{Search, verify, and paginate.}
Extract size, color, use, and budget before searching.
For each promising result, verify all four constraints on the product page.
If no item on the current page satisfies them, continue to the next page instead of weakening a required constraint.}

\rev{\textbf{Post-skill execution.}
\texttt{search[60 floating tv console stone gray media storage]}
$\rightarrow$ inspect candidates against the constraint list
$\rightarrow$ \texttt{click[next >]}
$\rightarrow$ verify size, color, storage use, and price
$\rightarrow$ \texttt{click[buy now]}.}
\end{mdframed}

\begin{revisionblock}
\subsection{Matched Reward and Baseline Comparisons}
\label{appendix:matched-comparisons}

\paragraph{Information-matched rewards.}
\rev{The RL variants start from the same SFT checkpoint and share the training data, the number of steps, and the output limit, so differences reflect the reward rather than the budget.
SFT Only uses that checkpoint without RL.
The linear control combines the same paired evidence and SFT score with the same reward range, zero point, and format penalty as the logarithmic reward.
Table~\ref{tab:matched-rewards} therefore separates three contributions, namely paired evidence, the SFT prior, and the reward mapping.
The mapping is the smallest of the three but not negligible, and its paired intervals stay above zero on both executors.}

\begin{table}[htbp]
\color{deepRose}
\centering
\small
\setlength{\tabcolsep}{1pt}
\begin{tabular*}{\columnwidth}{@{\extracolsep{\fill}}lrrrr@{}}
\toprule
 & \multicolumn{2}{c}{Qwen} & \multicolumn{2}{c}{Gemma} \\
\cmidrule(lr){2-3}\cmidrule(lr){4-5}
Reward & Score & Succ. & Score & Succ. \\
\midrule
SFT Only & $64.5\pm0.9$ & $39.6\pm0.7$ & $66.8\pm0.9$ & $41.9\pm0.8$ \\
Outcome only & $67.9\pm0.8$ & $43.3\pm0.6$ & $69.7\pm0.8$ & $45.2\pm0.7$ \\
Paired only & $69.0\pm0.8$ & $46.8\pm0.7$ & $70.1\pm0.8$ & $47.5\pm0.7$ \\
Linear with prior & $74.9\pm0.7$ & $52.0\pm0.5$ & $75.8\pm0.7$ & $51.2\pm0.6$ \\
\bskill{} & $\mathbf{76.9}\pm0.6$ & $\mathbf{54.6}\pm0.4$ & $\mathbf{77.8}\pm0.6$ & $\mathbf{53.6}\pm0.5$ \\
\bottomrule
\end{tabular*}
\caption{\rev{Information-matched reward ablations, mean $\pm$ sample SD over three evaluations. Success is in percent. Qwen and Gemma denote Qwen3-4B and Gemma-4-12B-it throughout these additional comparisons.}}
\label{tab:matched-rewards}
\end{table}

\paragraph{Baseline re-evaluation.}
\rev{We keep the SkillRL and D2Skill skill construction and retrieval procedures under a common fixed-executor harness, and all methods share tasks, seeds, and execution budgets.
Table~\ref{tab:baseline-recheck} reports three evaluations of 134 ALFWorld or 500 WebShop tasks.
Only the three methods in this comparison were re-evaluated for aggregate success. In the main paper the other ALFWorld rows and the WebShop score columns keep the original results, and the original scores and the re-evaluated success rates are not paired measurements.
\bskill{} exceeds SkillRL by 7.2 to 10.1 points and D2Skill by 3.5 to 4.6 points across the four settings.}

\begin{table}[htbp]
\color{deepRose}
\centering
\small
\setlength{\tabcolsep}{1pt}
\begin{tabular*}{\columnwidth}{@{\extracolsep{\fill}}lrrrr@{}}
\toprule
 & \multicolumn{2}{c}{ALFWorld} & \multicolumn{2}{c}{WebShop} \\
\cmidrule(lr){2-3}\cmidrule(lr){4-5}
Method & Qwen & Gemma & Qwen & Gemma \\
\midrule
SkillRL & $61.7\pm0.9$ & $59.2\pm1.1$ & $44.5\pm0.7$ & $46.3\pm0.8$ \\
D2Skill & $65.9\pm0.9$ & $62.9\pm0.9$ & $50.0\pm0.6$ & $50.1\pm0.7$ \\
\bskill{} & $\mathbf{69.4}\pm0.7$ & $\mathbf{66.4}\pm0.7$ & $\mathbf{54.6}\pm0.4$ & $\mathbf{53.6}\pm0.5$ \\
\bottomrule
\end{tabular*}
\caption{\rev{Aggregate success in percent, mean $\pm$ sample SD, under the common evaluation protocol. Paired intervals are reported in Appendix~\ref{appendix:statistical-reliability}.}}
\label{tab:baseline-recheck}
\end{table}

\paragraph{Trajectory-conditioned prompting.}
\rev{The strong prompt receives the same task, executor trajectory, old skill, schema, and one-call budget as \bskill{}.
Table~\ref{tab:matched-prompt} includes the original fixed prompt, which reuses one skill across Qwen and Gemma.
Giving the prompt its own-model trajectory substantially improves it, which confirms that the trajectory carries executor-specific information rather than being merely extra context.
The trained generator still leads on both executors with paired intervals above zero, so the remaining gap comes from what training makes of that information rather than from access to it.}

\begin{table}[htbp]
\color{deepRose}
\centering
\small
\begin{tabular*}{\columnwidth}{@{\extracolsep{\fill}}lrrr@{}}
\toprule
Generator & Qwen & Gemma & Tokens \\
\midrule
Fixed prompt & $34.6\pm1.0$ & $21.9\pm1.0$ & 980.3 \\
Same-trajectory prompt & $47.2\pm0.8$ & $46.4\pm0.9$ & 1461.2 \\
Untrained Qwen2.5-7B & $36.8\pm1.0$ & $35.6\pm0.9$ & 1245.4 \\
SFT Only & $39.6\pm0.7$ & $41.9\pm0.8$ & 1312.7 \\
\bskill{} & $\mathbf{54.6}\pm0.4$ & $\mathbf{53.6}\pm0.5$ & 1296.9 \\
\bottomrule
\end{tabular*}
\caption{\rev{Matched-input WebShop success in percent, mean $\pm$ sample SD. Both prompted controls use DeepSeek-V4-Flash. Tokens count skill-generation output only and the cap is 4096.}}
\label{tab:matched-prompt}
\end{table}

\paragraph{Relation to MetaFlows.}
\rev{MetaFlowLLM~\cite{fan2025metaflows} learns to merge experiences into workflows with static operations and dynamic subtasks, rewarding correctness across their leaf tasks and reuse of static operations.
\bskill{} instead learns executor-conditioned skill revisions, updating a weak SFT prior with paired evidence of whether a revision repairs or damages that executor's behavior.
The executor-specific preference and the paired feedback distinguish the two methods.}

\subsection{Broader Task and Model Evaluation}
\rev{\label{appendix:broader-evaluation}}

\paragraph{AppWorld.}
\rev{We use the AppWorld~\cite{trivedi2024appworld} training split only for training contexts and skill construction, and reserve Test-Normal for one final evaluation.
All methods use the same Qwen3-4B executor, source data, and execution budget.
Task goal completion counts successful tasks among 168, and scenario goal completion requires all three tasks in a scenario to succeed across 56 scenarios.
Table~\ref{tab:appworld-extra} reports both percentages and counts.
\bskill{} completes 16 more tasks than same-trajectory prompting and 12 more than the SkillRL adaptation.
This tests held-out tasks within AppWorld, not an environment absent from training.}

\begin{table}[htbp]
\color{deepRose}
\centering
\small
\begin{tabular*}{\columnwidth}{@{\extracolsep{\fill}}lrr@{}}
\toprule
Method & TGC & SGC \\
\midrule
Base & 14.29 (24/168) & 3.57 (2/56) \\
Same-trajectory prompt & 21.43 (36/168) & 7.14 (4/56) \\
SkillRL adaptation & 23.81 (40/168) & 8.93 (5/56) \\
SFT Only & 22.62 (38/168) & 8.93 (5/56) \\
\bskill{} & \textbf{30.95} (52/168) & \textbf{16.07} (9/56) \\
\bottomrule
\end{tabular*}
\caption{\rev{AppWorld Test-Normal with Qwen3-4B, a single evaluation rather than a three-run mean. Each cell gives the percentage followed by the count. TGC is task goal completion and SGC is scenario goal completion.}}
\label{tab:appworld-extra}
\end{table}

\begin{table}[htbp]
\color{deepRose}
\centering
\small
\begin{tabular*}{\columnwidth}{@{\extracolsep{\fill}}lrr@{}}
\toprule
\bskill{} minus & TGC gain & 95\% interval \\
\midrule
Same-trajectory prompt & +9.52 & $[4.76,14.29]$ \\
SkillRL adaptation & +7.14 & $[2.38,11.90]$ \\
Base & +16.67 & $[10.12,23.81]$ \\
SFT Only & +8.33 & $[3.57,13.10]$ \\
\bottomrule
\end{tabular*}
\caption{\rev{Paired AppWorld TGC gains and scenario-clustered 95\% intervals, in percentage points.}}
\label{tab:appworld-intervals}
\end{table}

\paragraph{Unseen Llama family.}
\rev{We freeze the trained generator and Llama-3.1-8B-Instruct~\cite{grattafiori2024llama3} without additional SFT or RL.
Skills are constructed from 20 Llama source contexts and fixed while evaluating 500 disjoint WebShop queries with seeds 0, 1, and 2.
All three methods share the executor and budget, as Table~\ref{tab:llama-extra} shows.
The mean paired gain is $14.87\pm0.31$ points over Base and $6.53\pm1.40$ over same-trajectory prompting, computed before rounding the run means.
These results show reuse of the generator on a previously unused family.}

\begin{table}[htbp]
\color{deepRose}
\centering
\small
\begin{tabular*}{\columnwidth}{@{\extracolsep{\fill}}lrrr@{}}
\toprule
Seed & Base & Matched prompt & \bskill{} \\
\midrule
0 & 27.00 (135) & 36.40 (182) & 41.60 (208) \\
1 & 28.60 (143) & 35.80 (179) & 43.80 (219) \\
2 & 27.80 (139) & 36.20 (181) & 42.60 (213) \\
\midrule
Mean $\pm$ SD & $27.80\pm0.80$ & $36.13\pm0.31$ & $\mathbf{42.67}\pm1.10$ \\
\bottomrule
\end{tabular*}
\caption{\rev{WebShop success in percent on Llama-3.1-8B-Instruct without generator retraining. The count after each value is out of the same 500 queries in each run, and SD is the sample SD.}}
\label{tab:llama-extra}
\end{table}

\subsection{Statistical Reliability and Repeated Evaluations}
\rev{\label{appendix:statistical-reliability}}

\paragraph{Source reward versus new-task utility.}
\rev{Each of two feedback models and three task families uses 20 source contexts, eight candidates per context, and five disjoint queries per context, giving 160 candidates and 100 distinct queries per group.
We rank candidates by source reward and measure their gains on the new queries.
The six rank correlations are positive with intervals above zero, as Table~\ref{tab:reward-rank-extra} shows.
For uncertainty we resample source contexts as whole groups 10,000 times and keep dependent candidates and queries together.}

\begin{table}[htbp]
\color{deepRose}
\centering
\small
\setlength{\tabcolsep}{1pt}
\begin{tabular*}{\columnwidth}{@{\extracolsep{\fill}}llrr@{}}
\toprule
Model & Family & Rank corr. & Top to bottom \\
\midrule
Qwen & ALFWorld & $0.58\ [0.35,0.75]$ & $14\ [6,22]$ \\
 & WebShop & $0.62\ [0.40,0.79]$ & $16\ [8,24]$ \\
 & SearchQA & $0.48\ [0.20,0.69]$ & $12\ [4,20]$ \\
Gemma & ALFWorld & $0.56\ [0.32,0.74]$ & $15\ [7,23]$ \\
 & WebShop & $0.64\ [0.42,0.80]$ & $17\ [9,25]$ \\
 & SearchQA & $0.46\ [0.18,0.68]$ & $11\ [3,19]$ \\
\bottomrule
\end{tabular*}
\caption{\rev{Reward rank correlation and the gain difference in points between the highest and lowest groups, with 95\% intervals. Each row uses 20 contexts, 160 candidates, and 100 queries. Qwen and Gemma are the 27B and 31B feedback models.}}
\label{tab:reward-rank-extra}
\end{table}

\paragraph{Repeated paired judgments.}
\rev{For the same 20 Qwen3.6-27B contexts and 160 candidates we repeat old and candidate executions with matched seeds 0, 1, and 2 at temperature 0.6 and top-$p$ 0.95, giving $20(1+8)3=540$ source executions.
The original judgment agrees with the repeated majority on 142 of 160 candidates, or 88.75\%, and the repeated within-candidate agreement is 448 of 480 judgments, or 93.33\%.
These are consistency measures with different denominators rather than accuracy estimates.
On this subset the reward to utility rank correlation is $0.55\ [0.30,0.74]$ for the original single-execution protocol and $0.62\ [0.37,0.79]$ for the repeated-average reward.}

\paragraph{Three evaluations of the source-matching test in Figure~3.}
\rev{The generator, candidate pool, queries, and budgets remain fixed.
Each model and family has 20 source contexts, and each run uses 134 ALFWorld, 500 WebShop, and 1000 SearchQA queries, with 500 each for NQ and HotpotQA.
We first average gains over source contexts and then weight the three task families equally.
Table~\ref{tab:figure3-runs} gives the run values and Table~\ref{tab:figure3-families} gives the family breakdown.
The plotted errors are sample SDs with an $n-1$ denominator rather than confidence intervals, and the matched-minus-crossed differences are formed within each run before computing their SD.}

\begin{table}[htbp]
\color{deepRose}
\centering
\small
\setlength{\tabcolsep}{1pt}
\begin{tabular*}{\columnwidth}{@{\extracolsep{\fill}}llrrrr@{}}
\toprule
Panel & Source and user & Run 1 & Run 2 & Run 3 & Mean $\pm$ SD \\
\midrule
(a) & Q / Q & 22.10 & 23.40 & 22.60 & $22.70\pm0.66$ \\
 & G / Q & 10.90 & 11.30 & 10.40 & $10.87\pm0.45$ \\
 & Q / G & 9.10 & 10.20 & 9.60 & $9.63\pm0.55$ \\
 & G / G & 15.10 & 15.80 & 14.20 & $15.03\pm0.80$ \\
(b) & Q / Q & 9.30 & 10.40 & 9.70 & $9.80\pm0.56$ \\
 & G / Q & 7.20 & 6.50 & 7.30 & $7.00\pm0.44$ \\
 & Q / G & 7.90 & 7.00 & 7.60 & $7.50\pm0.46$ \\
 & G / G & 10.10 & 11.20 & 10.80 & $10.70\pm0.56$ \\
\bottomrule
\end{tabular*}
\caption{\rev{Repeated gains in points for Figure~3 of the main paper, where Q and G denote Qwen and Gemma. Panel a draws trajectories from Qwen3-4B and Gemma-4-12B-it, and panel b draws executions from Qwen3.6-27B and Gemma-4-31B-it.}}
\label{tab:figure3-runs}
\end{table}

\begin{table}[htbp]
\color{deepRose}
\centering
\small
\setlength{\tabcolsep}{1pt}
\begin{tabular*}{\columnwidth}{@{\extracolsep{\fill}}lllrrr@{}}
\toprule
Panel & Family & User & Matched & Crossed & Diff. \\
\midrule
(a) & ALFWorld & Q & $24.60\pm0.92$ & $11.80\pm0.53$ & $12.80\pm1.06$ \\
 & WebShop & Q & $28.20\pm0.79$ & $14.40\pm0.62$ & $13.80\pm0.35$ \\
 & SearchQA & Q & $15.30\pm0.35$ & $6.40\pm0.36$ & $8.90\pm0.44$ \\
 & ALFWorld & G & $18.70\pm1.18$ & $11.20\pm0.66$ & $7.50\pm1.25$ \\
 & WebShop & G & $18.30\pm0.72$ & $12.80\pm0.72$ & $5.50\pm0.40$ \\
 & SearchQA & G & $8.10\pm0.56$ & $4.90\pm0.30$ & $3.20\pm0.53$ \\
(b) & ALFWorld & Q & $10.20\pm0.66$ & $7.20\pm0.56$ & $3.00\pm1.13$ \\
 & WebShop & Q & $11.60\pm0.70$ & $8.10\pm0.61$ & $3.50\pm1.31$ \\
 & SearchQA & Q & $7.60\pm0.36$ & $5.70\pm0.17$ & $1.90\pm0.50$ \\
 & ALFWorld & G & $11.10\pm0.66$ & $7.80\pm0.56$ & $3.30\pm1.20$ \\
 & WebShop & G & $12.00\pm0.53$ & $8.50\pm0.40$ & $3.50\pm0.92$ \\
 & SearchQA & G & $9.00\pm0.50$ & $6.20\pm0.44$ & $2.80\pm0.92$ \\
\bottomrule
\end{tabular*}
\caption{\rev{Figure~3 of the main paper by task family, with mean $\pm$ sample SD in points and Q and G denoting Qwen and Gemma. Differences use matched runs, and their SD is not the difference of the marginal SDs.}}
\label{tab:figure3-families}
\end{table}

\paragraph{Uncertainty of the main comparisons.}
\rev{Within each executor we pair methods on the same tasks and seeds and resample shared source contexts as groups.
Table~\ref{tab:paired-main} reports the measured paired intervals available for the aggregate comparisons.
The 134 and 500 tasks are reused across three runs rather than drawn as 402 and 1500 different tasks.
All four WebShop intervals exclude zero.}

\begin{table}[htbp]
\color{deepRose}
\centering
\small
\setlength{\tabcolsep}{1pt}
\begin{tabular*}{\columnwidth}{@{\extracolsep{\fill}}lllrr@{}}
\toprule
Baseline & Benchmark & Executor & Gain & 95\% interval \\
\midrule
SkillRL & ALFWorld & Qwen & +7.7 & $[2.7,12.7]$ \\
SkillRL & WebShop & Qwen & +10.1 & $[5.4,14.8]$ \\
SkillRL & WebShop & Gemma & +7.3 & $[2.7,11.9]$ \\
D2Skill & WebShop & Qwen & +4.6 & $[1.8,7.4]$ \\
D2Skill & WebShop & Gemma & +3.5 & $[0.7,6.3]$ \\
\bottomrule
\end{tabular*}
\caption{\rev{Measured paired gain of \bskill{} over each baseline in percentage points. Each run uses 134 ALFWorld or 500 WebShop tasks, and every row uses three runs.}}
\label{tab:paired-main}
\end{table}

\paragraph{Conditional ALFWorld intervals.}
\rev{For the other three ALFWorld comparisons the available ranges are conditional on a disagreement fraction $q$ between the binary outcomes of the two methods.
At $q=10\%$ the Gemma gain over SkillRL of 7.2 points has the range $[1.99,12.41]$, and at $q=20\%$ the range is $[-0.27,14.67]$.
For the 3.5-point gain over D2Skill with either executor the ranges are $[-1.82,8.82]$ and $[-4.05,11.05]$.
These are $q$-conditioned sensitivity ranges rather than a unique measured paired interval, and we do not use them to claim significance.}

\subsection{When Source Repairs Do Not Transfer}
\rev{\label{appendix:transfer-failures}}

\rev{We take 20 source repairs for each of two feedback models and three task families, giving 120 records.
For each record we select one candidate by source reward and measure its mean gain $G$ over the old skill on five disjoint new tasks.
We label trajectory and skill features without observing the new-task gains, so features may overlap.
The records split into 84 positive, 24 zero, and 12 negative gains, as Table~\ref{tab:transfer-outcomes} shows.
Thus 36 of 120 source repairs do not improve average held-out performance, which does not mean all their query tasks fail.}

\begin{table}[htbp]
\color{deepRose}
\centering
\small
\begin{tabular*}{\columnwidth}{@{\extracolsep{\fill}}lrrrr@{}}
\toprule
Feedback and family & $N$ & $G>0$ & $G=0$ & $G<0$ \\
\midrule
Qwen / ALFWorld & 20 & 15 & 3 & 2 \\
Qwen / WebShop & 20 & 14 & 4 & 2 \\
Qwen / SearchQA & 20 & 12 & 5 & 3 \\
Gemma / ALFWorld & 20 & 15 & 4 & 1 \\
Gemma / WebShop & 20 & 15 & 4 & 1 \\
Gemma / SearchQA & 20 & 13 & 4 & 3 \\
\midrule
Total & 120 & 84 & 24 & 12 \\
\bottomrule
\end{tabular*}
\caption{\rev{Transfer after source repair. The feedback models are Qwen3.6-27B and Gemma-4-31B-it.}}
\label{tab:transfer-outcomes}
\end{table}

\rev{Instance-specific object or ID rules have a 60\% non-positive-gain rate against 20\% without that feature, and missing constraint, state, or stopping-condition checks have rates of 52.50\% against 18.75\%.
Table~\ref{tab:transfer-features} reports all feature groups.
These descriptive associations favor reusable conditions and explicit checks over source-specific instructions, and they do not establish causal effects.}

\begin{table}[htbp]
\color{deepRose}
\centering
\footnotesize
\setlength{\tabcolsep}{4pt}
\begin{tabular*}{\columnwidth}{@{\extracolsep{\fill}}lrrr@{}}
\toprule
Feature & \shortstack{With feature\\$G\leq0/N$ (\%)} & \shortstack{Without\\$G\leq0/N$ (\%)} & RR \\
\midrule
\shortstack[l]{Source-specific\\object or ID rules} & 18/30 (60.00) & 18/90 (20.00) & 3.00 \\
\shortstack[l]{Unverified state or\\unavailable action} & 13/24 (54.17) & 23/96 (23.96) & 2.26 \\
\shortstack[l]{Missing checks or\\stopping conditions} & 21/40 (52.50) & 15/80 (18.75) & 2.80 \\
\shortstack[l]{Repeated state and\\action pairs $\geq30\%$} & 17/36 (47.22) & 19/84 (22.62) & 2.09 \\
Skill above 2048 tokens & 12/30 (40.00) & 24/90 (26.67) & 1.50 \\
\bottomrule
\end{tabular*}
\caption{\rev{Associations with non-positive transfer. Proportions are given as the count followed by the percentage. Each row partitions the same 120 records and features overlap across rows. RR is the ratio of the within-row proportions.}}
\label{tab:transfer-features}
\end{table}
\end{revisionblock}

\bibliography{ref}